\ifdefined\XeTeXversion
  
  \RequirePackage[T1]{fontenc}
\fi
\documentclass[letterpaper,10pt,conference]{ieeeconf}
\ifdefined\XeTeXversion\else\usepackage[T1]{fontenc}\fi
\usepackage{amsmath,amssymb}
\usepackage{graphicx}
\usepackage{booktabs,array,tabularx}
\usepackage{cite}
\usepackage{xcolor}
\ifdefined\XeTeXversion
  \makeatletter
  \renewcommand{\textminus}{{%
    \def\boldseries{b}%
    \ifx\f@series\boldseries\font\minusfont=ptmb8r at \f@size pt\relax
    \else\font\minusfont=ptmr8r at \f@size pt\relax\fi
    \minusfont\char12\relax}}
  \makeatother
\fi

\title{\LARGE\bfseries Do Humanoid Motion Trackers Execute the Flights\\They Are Asked For? A Flight-Event Audit}
  \IEEEoverridecommandlockouts
  \author{Zihao~Lian$^{1}$, Junjie~Qiao$^{1}$, Chenxu~Zhao$^{1}$, Xueguan~Song$^{1,2}$, and Ziyun~Kan$^{1,2}$%
    \thanks{This work was supported in part by the Fundamental and Interdisciplinary
      Disciplines Breakthrough Plan of the Ministry of Education of China under
      Grant~JYB2025XDXM208, in part by the National Natural Science Foundation of
      China under Grant~12372040, and in part by the Fundamental Research Funds
      for the Central Universities under Grant~DUT24RC(3)069.
      \textit{(Corresponding author: Ziyun Kan.)}}%
    \thanks{$^{1}$Zihao Lian, Junjie Qiao, Chenxu Zhao, Xueguan Song, and Ziyun Kan are with
      the School of Mechanical Engineering, Dalian University of Technology,
      Dalian 116024, China (e-mail: \texttt{kanziyun@dlut.edu.cn}).}%
    \thanks{$^{2}$Xueguan Song and Ziyun Kan are also with the State Key Laboratory
      of High-Performance Precision Manufacturing, Dalian University of Technology,
      Dalian 116024, China.}%
    \thanks{This work has been submitted to the IEEE for possible publication. Copyright may be transferred without notice, after which this version may no longer be accessible.}%
  }

\begin{document}
\maketitle
\thispagestyle{empty}
\pagestyle{empty}

\begin{abstract}
A humanoid can complete a jump without falling yet land before its reference.
Early landing can decide whether a robot clears a gap or reaches a target.
We score takeoff, touchdown, airtime, and landing support for flights in the BONES-SEED G1 library.
Many references are inconsistent with gravity: their center-of-mass trajectories accelerate downward at a median 0.83 g, so they ask for more airtime than their own takeoff speed allows.
On 7,784 such flights, five tracking deployments complete 14\% to 35\% against reference timing and 33\% to 54\% against ballistic timing, and the two leading deployments swap order.
Much of the launch-speed shortfall lies in the references.
When we retime 336 references to their ballistic duration, the executed flights stay close to the originals: against the same ballistic target, completion changes by at most 3 percentage points wherever both runs can be judged.
The gain comes mainly from correcting the target, not from new behavior.
On a physical G1, median visible airtime stays below the ballistic duration in every tested condition.
Benchmarks for dynamic motions should check references against ballistic timing before comparing trackers.
\end{abstract}

\section{Introduction}\label{sec:intro}

A humanoid can finish a jump upright and still land too soon. For a teleoperator who relies on the robot to clear a gap, lost airtime matters even when the mean pose error over the motion is small~\cite{sonic,twist2,humanoidarena}. As motion trackers acquire more diverse skills~\cite{supermimic,gmt,sonic}, how should we judge a flight that ends early?

\begin{figure}[t]
\centering
\includegraphics[width=\columnwidth]{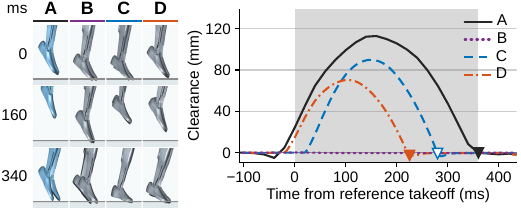}
\caption{One simulated jump. A--D denote the reference, MLP264, SONIC and SuperMimic (repro.). Rows show nominal takeoff, peak clearance and landing. Curves show lower-sole clearance. Shading marks the reference interval $T_c$ (0--360\,ms). Triangles mark reference touchdown and the return of load above 5\,N. For D, the joint load-and-clearance criterion ends at 220\,ms and load returns at 225\,ms.}
\label{fig:intro}
\end{figure}

Fig.~\ref{fig:intro} illustrates the problem. Humanoid-GPT's MLP264~\cite{hgpt} produces no qualifying flight, while ground load returns 80\,ms before the reference touchdown for SONIC and 135\,ms before it for SuperMimic (repro.), our reproduction of that policy. An early landing might point to a weak launch, but it might also reflect an inconsistency in the request itself.

Retargeting can preserve the duration of a human jump while changing its vertical displacement. In free flight, however, gravity governs the center of mass (CoM): the vertical takeoff speed and the change in CoM height determine when the body reaches the landing height on descent~\cite{linthorne,yamashita}. The same execution can therefore be scored against two targets. The library specifies when the robot should land, whereas the ballistic target tests fidelity to the launch. Clearing the gap may instead require a faster launch that preserves the requested duration.

We ask three questions about flights in BONES-SEED G1.
\emph{First, are retargeted flights consistent with gravity?}
We compare fitted accelerations in human and robot trajectories and separate the speed shortfall already present in the reference from the gap between reference and execution.
\emph{Second, how do the target and tolerances change the assessment of trackers?}
We score both endpoints, airtime and landing support for five frozen deployments on the same 7,784 high-excess requests, keeping those with no executed flight.
\emph{Third, do trackers land on time when the reference is consistent in timing?}
We retime individual flights and rerun the controllers; comparing these runs with rescored original executions separates a change in the target from a change in the robot's behavior.

Finally, we test how two trackers respond to longer flights and faster launches, and we measure visible airtime on a physical G1. Code will be released upon publication.

\section{Related Work}\label{sec:related}

\emph{Whole-body motion tracking.}
Reference-conditioned policies learn to imitate human motion, recover from perturbations, and infer movements from partial observations~\cite{deepmimic,phc,maskedmimic}.
Large-scale training and differentiable world models have expanded the repertoire of individual humanoid policies~\cite{supermimic,gmt,beyondmimic,sonic,hgpt,scalebfm}.
Recent systems accommodate diverse command interfaces~\cite{h2o,omnih2o,hover,twist2,metatron}, support manipulation under load~\cite{heft}, and improve transfer to hardware through dynamics alignment~\cite{asap}.
Motion-level success rates and frame-averaged pose errors summarize performance across these tasks, yet a brief loss of contact may occupy only a small fraction of a sequence.

\emph{Retargeting and physical consistency.}
Kinematic retargeting maps human motion capture~\cite{amass,lafan1,motionbricks} to robot configurations by matching poses across morphologies~\cite{gmr,umr}.
Kinodynamic methods incorporate contact and momentum constraints~\cite{kdmr,spark}, while retiming adjusts duration to account for dynamic cost or body scale~\cite{mccann,humble,dtmr}.
For example, HuMBLE rescales time with spatial scale to preserve gravitational acceleration~\cite{humble}. AdaMimic instead adapts the tracking objective to the robot's capabilities~\cite{adamimic}.
To improve physical plausibility, STMR retimes quadruped motions under constraints~\cite{stmr}, PHUMA curates locomotion data~\cite{phuma}, OmniTrack generates references in simulation~\cite{omnitrack}, and KungfuBot's PBHC corrects contact artifacts~\cite{kungfubot}.
We instead ask whether gravity permits the duration of each flight in an existing library, given its takeoff speed and endpoint heights.

\emph{Event timing in motion evaluation.}
HumanTracker learns a human-aligned metric sensitive to contact timing~\cite{humantracker}.
Pro-HOI measures the delay between a contact command and contact onset during object transport~\cite{prohoi}.
Ghorbani estimates gravitational acceleration from the flight phases of generated motions~\cite{ghorbani}.
We connect these lines of work by evaluating both boundaries of each requested flight, the intervening duration, and the support established after touchdown, and we keep an event in the analysis even when the tracker never leaves the ground.

\section{Measuring Flight Events}\label{sec:setup}

\subsection{From library motions to flight requests}

We resampled BONES-SEED G1~\cite{motionbricks,sonic} (Motion Data by Bones Studio, \texttt{https://bones.studio/}) from 120 to 50\,Hz and excluded terrain and object interactions, leaving 129,491 motions. Table~\ref{tab:flight-clocks} lists the samples; a recording group contains the clips and reflections from one take.

A nominal flight is a maximal run of at least two consecutive poses in which all 33 collision geometries are more than 20\,mm above ground. Each interval starts at the first qualifying sample and ends at the first subsequent failure. For vertical center-of-mass speed $v$ at takeoff and height change $\Delta z$ (final minus initial), the ballistic time to the descending crossing is
\begin{equation}
 B(v,\Delta z) = (v+\sqrt{v^2-2g\Delta z})/g,
 \label{eq:ballistic}
\end{equation}
when real and positive, with $g=9.81$\,m/s$^2$. Nominal excess subtracts this prediction from the nominal duration, using nominal endpoints and the stored generalized velocity mapped through the CoM Jacobian. We retain motions with at least one excess of 30\,ms or more (high), together with their other flights below 30\,ms (low), and exclude 940 undefined excesses.

For scoring, a nominal flight must overlap a unique bounded run of at least two poses with both soles above 5\,mm, and vice versa. Its endpoints $t^r_{\rm to}$ and $t^r_{\rm td}$ give the duration $T_c$. At the first clear frame $i$, we compute the vertical CoM speed $v_0$ from the Jacobian and generalized velocities centered-differenced between poses $i\pm1$ at 50\,Hz, including relative root rotations, and evaluate $B$ at $v_0$ and the new endpoint heights. Thus $E=T_c-B$ can differ from the nominal excess.

\begin{table*}[t]
\vspace*{6bp}
\centering
\footnotesize
\caption{Samples by analysis. Counts refer to flight requests unless a different unit is shown}
\label{tab:flight-clocks}
\setlength{\tabcolsep}{3pt}
\begin{tabular*}{\textwidth}{@{\extracolsep{\fill}}llrrll@{}}
\toprule
Sample & Selection & $n$ & Groups & Deployment & Section\\
\midrule
Deployment checks & SEED / Xsens / jumps, respectively & 100 / 32 / 48 motions & 100 / --- / 48 & H, X, S & III\\
Enrolled & At least one nominal high-excess flight & 5,589 motions & 1,386 & S, M & III\\
All high & Nominal excess $\geq30$\,ms & 8,043 & 1,386 & S, M & III, V\\
Common high & All high in 5,379 motions finished by S & 7,784 & 1,348 & All & III--VI\\
Same motions, low & Nominal excess $<30$\,ms in enrolled motions & 5,568 & 500 & All & III, V\\
Acceleration & Nominal library flights with at least five frames & 25,369 & 2,602 & Reference & IV\\
Estimator & All valid executions / zero ground force & 47,802 / 19,773 & --- & All & III\\
Calibration & Executed flights for checking the quadratic fit & 4,175 & 701 & M & IV\\
LAFAN1 & Matched human and robot windows & 141 & 19 clips & Reference & IV\\
Screenable / valid & Common high with $T_c$ / with $T_c$ and $B$ & 7,009 / 6,445 & 1,194 / 1,042 & All & IV, V\\
Clean / fitted & Valid, no penetration, $T_c\leq1$\,s / also five frames & 4,221 / 4,154 & 874 / 845 & All & IV, V\\
Crossing & Both 50 and 120\,Hz estimates of $B$ valid & 6,335 & 1,033 & S, M & IV, V\\
Matched & Both timing measures and valid $B$ for both leaders & 2,978 & 649 & S, M & V\\
Stratified / valid & Common high by duration and validity / valid $B$ & 1,000 / 829 & 609 / 500 & All & V, VI\\
Retimed & Edits passing timing, clearance and joint checks & 336 & 242 & All & VI\\
Extended & Equal numbers from the two nominal strata & 240 motions & 240 & S, M & VII\\
Natural & Disjoint pose-matched high-excess pairs & 313 pairs & 626 & All & VII\\
Launch edits & Low at $+80$\,ms / high at original duration & 44 / 85 & 44 / 85 & S, M & VII\\
Physical & Six jumps at two durations, three trials each & 36 trials & 6 & S & VIII\\
\bottomrule
\end{tabular*}
\par\smallskip
\begin{minipage}{\textwidth}\scriptsize
S denotes SONIC and M denotes SuperMimic (repro.). All adds Metatron, HEFT (H) and ScaleBFM-XL (X). Groups count recording takes where available. Table~\ref{tab:speeds} lists the deployment-specific launch samples. Table~\ref{tab:retime} separates pairs with measurable flights from those with resolvable scores.
\end{minipage}
\par\vspace{-6bp}
\end{table*}

\subsection{Deployments and coverage}

We freeze the released SONIC~\cite{sonic}, Metatron~\cite{metatron}, HEFT~\cite{heft} and ScaleBFM-XL~\cite{scalebfm} weights trained on BONES-SEED data. We trained our SuperMimic reproduction on all 129,491 motions in mjlab~\cite{mjlab} with MuJoCo Warp~\cite{mjwarp} and froze it after 268,000 parallel steps; hereafter, SuperMimic refers to this deployment. The package gives its training configuration and the settings of all five deployments.

SONIC and SuperMimic preview joints and relative orientation up to 900\,ms ahead without global position feedback, and SuperMimic also observes reference root height through 180\,ms. Metatron uses simulated pelvis and torso poses with horizontally aligned targets, HEFT uses reference height and root-relative displacements, and ScaleBFM-XL uses simulated global root position.

All policies run on level ground in MuJoCo~\cite{mujoco}, acting every 20\,ms with 5\,ms integration. The common stop triggers when pelvis, ankle or wrist height errors exceed 0.25\,m or pelvis rotation error exceeds 1\,rad, whereas SuperMimic's native stop tests pelvis height (0.25\,m) and projected-gravity $z$ error (0.8). Unless specified otherwise, we use these respective rules.

In separate checks, HEFT finished 98 of 100 SEED motions, global ScaleBFM-XL passed the published position test on 30 of 32 motions selected by hash from its authors' 839 Xsens retargetings, and SONIC finished 1,458 of 1,536 jump trials. SuperMimic reached a mean normalized return of 0.9605. We found no comparable published test of Metatron for this deployment.

The common high set includes only motions that SONIC finished. Among its 6,445 valid $B$ estimates, 6,403 have $E\geq30$\,ms. Even among the nominally low-excess flights from the same enrolled motions, a set that also includes motions SONIC did not finish, 67.0\% of valid estimates reach this threshold.

\subsection{Measuring when the robot leaves and returns}

For the primary timing analysis, we apply the 50\,Hz reference clearance rule to the executed poses. Let $X=t^e_{\rm td}-t^e_{\rm to}$ denote the executed airtime and $D=t^e_{\rm to}-t^r_{\rm to}$ the takeoff delay. The touchdown lead $L=t^r_{\rm td}-t^e_{\rm td}$, which is positive for early landings, satisfies
\begin{equation}
 L=\underbrace{(T_c-B)}_{\text{reference excess }E}-D+\underbrace{(B-X)}_{\text{airtime shortfall}}.
 \label{eq:lead-identity}
\end{equation}
Holding this flight fixed and moving the target to $t^r_{\rm to}+B$ gives a lead of $L-E$.

An alternative clock uses total vertical ground force $\leq5$\,N, sampled at 5\,ms intervals. For each rule, we first require mutually unique positive overlap with a reference interval across both strata, and then at least two samples and observations on both sides. We estimate the executed vertical launch speed $v_{\rm exec}$ at the geometric frame as for $v_0$; for force, we use the instantaneous speed at the start of the first unloaded bin.

To check the estimator, we computed $E_{\rm exec}$ from executed geometric durations, speeds and heights. On 19,773 flights with zero vertical ground force at every 5\,ms sample, deployment medians were 0.08--0.15\,ms. Of all 47,802 valid estimates, the 895 with $E_{\rm exec}\geq30$\,ms all included contact.

\subsection{Scoring event completion}

Completion requires two consecutive 5\,ms samples with force $\leq5$\,N and both soles above 2\,mm. All requests in a motion compete for bounded flights under this joint rule, and both endpoints must fall within $\pm100$\,ms of their targets; even disjoint intervals can qualify. We maximize the number of one-to-one matches and then minimize the total absolute endpoint error. A match must also last 0.70--1.30 times the target duration and pass a fall-and-support check. For ballistic scoring, we keep the reference takeoff, replace $T_c$ with $B$ and repeat the assignment.

The landing window ends 300\,ms after touchdown or 100\,ms before the next reference takeoff, whichever comes first. Within this window, we reject pelvis height error above 0.25\,m, projected-gravity $z$ error above 0.8, or non-foot load above 5\,N when reference non-foot clearance exceeds 5\,mm. Starting 45\,ms after touchdown, summed foot load must exceed 5\,N for at least 90\% of the remaining window, with no gap longer than 20\,ms. An empty landing window waives all checks, including posture, whereas if the next takeoff leaves fewer than ten support samples in a nonempty window, we waive only the support test.

Missing targets count as unresolved. At the end of observation, a request is also unresolved if a qualifying flight could still occur or a required check remains undecided. However, a fragment too short to qualify even with the remaining time cannot by itself leave a request unresolved, and an observed excessive support gap already fails an applicable test. A resolvable unmatched request counts as missed if no flight overlaps it and as incomplete otherwise. Unless stated otherwise, we report pointwise 95\% intervals from 2,000 recording-group bootstrap samples, keeping paired observations together.

\section{Are Retargeted Flights Consistent with Gravity?}\label{sec:audit}

\subsection{Acceleration and landing poses}

In free flight, the vertical CoM follows a parabola. Following Ghorbani~\cite{ghorbani}, we fit a quadratic by least squares to the whole-body CoM height on each nominal flight with at least five airborne frames. With time centered on its mean $\bar t$, the fitted downward acceleration is $g_{\rm eff}$ in
\begin{equation}
 z(t_i) = c + u(t_i-\bar t)-\tfrac{1}{2}g_{\rm eff}(t_i-\bar t)^2+\epsilon_i.
 \label{eq:geff}
\end{equation}
As a check, the median estimate on 4,175 simulated flights from 701 recording groups is $1.0002\,g$.

Across 11,827 BONES-SEED G1 motions, by contrast, the median is $0.833\,g$ at 120\,Hz and $0.831\,g$ over the same intervals at 50\,Hz. For human motion, we estimated CoM height with anthropometric segment masses; in 25,364 finite 120\,Hz fits, the medians are $1.01\,g$ with performer-specific proportions and $1.08\,g$ on SOMA, a standardized human skeleton~\cite{soma}.

In LAFAN1~\cite{lafan1}, the median drops from $0.90\,g$ in humans to $0.43$--$0.48\,g$ in the public LAFAN1 Retargeting Dataset (lvhaidong, Hugging Face) for Unitree G1, H1 and \mbox{H1-2}. Rescaling vertical displacement at fixed times scales acceleration proportionally~\cite{humble}, and segment masses also affect the CoM path.

How reliable are the endpoints? We flag reference sole penetration at touchdown and durations above 1,000\,ms, a conservative screen given a 99th percentile of 560\,ms for the windows used to fit human motion. Of 7,009 measurable high requests, 2,394 (34.2\%) show penetration and 37 (0.53\%) exceed the bound. The remaining 775 lack endpoints. Requiring both targets and neither flag leaves 4,221 clean requests, on which median $g_{\rm eff}$ remains low at $0.784\,g$ over 4,154 fitted intervals.

Estimating $v_0$ instead at the unique upward 5\,mm crossing in the 120\,Hz data within the 50\,Hz takeoff bracket, with endpoint heights fixed, raises $B$ by a median of 7.75\,ms. Of 6,335 valid pairs, 726 (11.46\%) then move below $E=30$\,ms, while the nominal strata stay fixed.

\begin{table}[t]
\vspace*{6bp}
\centering
\scriptsize
\caption{Median vertical launch shortfalls (m/s) in the common high set and its clean subset}
\label{tab:speeds}
\setlength{\tabcolsep}{1pt}
\begin{tabular*}{\columnwidth}{@{\extracolsep{\fill}}lrrrrrr@{}}
\toprule
& & & \multicolumn{2}{c}{Execution} & \multicolumn{2}{c}{Total} \\
\cmidrule(lr){4-5}\cmidrule(l){6-7}
Deployment & $n$/groups & Ref. & Geom. & Force & Geom. & Force\\
\midrule
SONIC & 3812/802 & $0.397$ & $0.155$ & $-0.099$ & $0.567$ & $0.314$ \\
\quad Clean & 2216/603 & $0.397$ & $0.225$ & $-0.030$ & $0.622$ & $0.369$ \\
\addlinespace[1.3pt]
SuperMimic (repro.) & 4700/857 & $0.375$ & $0.229$ & $-0.035$ & $0.634$ & $0.366$ \\
\quad Clean & 2876/701 & $0.371$ & $0.288$ & $0.013$ & $0.679$ & $0.409$ \\
\addlinespace[1.3pt]
Metatron & 1723/639 & $0.361$ & $0.405$ & $0.149$ & $0.799$ & $0.546$ \\
\quad Clean & 1037/426 & $0.368$ & $0.455$ & $0.196$ & $0.849$ & $0.582$ \\
\addlinespace[1.3pt]
HEFT & 3605/880 & $0.363$ & $0.423$ & $0.176$ & $0.815$ & $0.558$ \\
\quad Clean & 2330/656 & $0.357$ & $0.445$ & $0.201$ & $0.830$ & $0.573$ \\
\addlinespace[1.3pt]
ScaleBFM-XL & 3108/844 & $0.379$ & $0.374$ & $0.100$ & $0.791$ & $0.518$ \\
\quad Clean & 1963/625 & $0.375$ & $0.414$ & $0.137$ & $0.814$ & $0.533$ \\
\bottomrule
\end{tabular*}
\par\smallskip
\begin{minipage}{\columnwidth}\scriptsize
Each row uses the same requests at both instants. The reference and execution terms in~\eqref{eq:split} have separate medians, which need not sum to the total median.
\end{minipage}
\par\vspace{-6bp}
\end{table}

\begin{figure*}[t]
\vspace*{5bp}
\centering
\includegraphics[width=490bp]{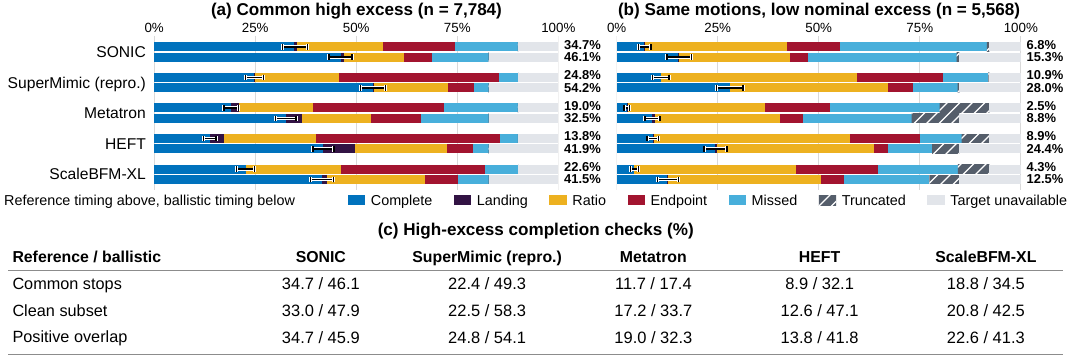}
\caption{Reference (upper) and ballistic (lower) scores. (a) Common high group with harmonized stopping. (b) Nominal low-excess flights in the same enrolled motions with original stops, including motions SONIC did not finish. (c) High-set checks, varying one rule at a time. Bar labels give completion and whiskers show 95\% group intervals. Missing targets and unresolved truncations stay in the denominator. Other outcomes record a miss or the first failed check (assignment, duration or landing).}
\label{fig:census}
\par\vspace{-5bp}
\end{figure*}

\subsection{How much launch speed is missing?}

Reaching the landing height after $T_c$ requires a speed $v_{\rm req}=\Delta z/T_c+gT_c/2$, so the total shortfall splits into a reference term and an execution term,
\begin{equation}
 v_{\rm req}-v_{\rm exec}=(v_{\rm req}-v_0)+(v_0-v_{\rm exec}).
 \label{eq:split}
\end{equation}
We require both geometric and force matches and a unique reference crossing. The median reference term is 0.36--0.40\,m/s (Table~\ref{tab:speeds}). At clearance, every median execution term is positive. At unloading, SONIC and SuperMimic have negative medians, although only SONIC retains that sign on clean requests. Unloading can precede clearance, and each 5\,ms of free flight costs about 0.05\,m/s.

\section{How Do Targets and Tolerances Affect Tracker Rankings?}\label{sec:census}

\subsection{Two targets for the same execution}

We first limit differences in exposure to early termination. Across all enrolled motions, SONIC stops early 210 times and SuperMimic three times. By construction, SONIC finishes every common high motion, while SuperMimic keeps its native stop (two motions, leaving one reference and five ballistic outcomes unresolved by truncation). We disable stops for Metatron, HEFT and global ScaleBFM-XL. Reference and ballistic scores are computed on the same executions.

Completion spans 13.8--34.7\% against the reference and 32.5--54.2\% against $B$ (Fig.~\ref{fig:census}a). The two leaders swap order: SONIC leads SuperMimic by 9.92 percentage points (pp) [8.17, 11.63] against the reference but trails it by 8.05\,pp [6.56, 9.53] against $B$. Under common stops, using a separate full-pose recording for SuperMimic, the signed gaps are $+12.3$ and $-3.2$\,pp. Common stops truncate 0, 437, 2,277, 1,487 and 838 of the 5,379 motions, in the row order of Fig.~\ref{fig:census}a.

For SONIC and SuperMimic, we also varied the endpoint tolerance (50, 100, 150\,ms) and the duration ratio (0.8--1.2, 0.7--1.3, 0.6--1.3). Against the reference, SONIC leads SuperMimic except at the widest combination, whereas SuperMimic leads in all nine tests against $B$ and throughout both grids on nominal low-excess flights (Fig.~\ref{fig:census}b).

\begin{table*}[t]
\centering
\footnotesize
\caption{Retiming at a fixed ballistic target. Absolute timing changes, measurability and completion on 336 requests}
\label{tab:retime}
\setlength{\tabcolsep}{1.3pt}
\begin{tabular*}{\textwidth}{@{\extracolsep{\fill}}lrrrrcrrrr@{}}
\toprule
& \multicolumn{3}{c}{Median / P90 (ms)} & \multicolumn{1}{c}{Measurable} & \multicolumn{1}{c}{Completed} & \multicolumn{4}{c}{R$-$B (pp) [95\% interval]}\\
\cmidrule(lr){2-4}\cmidrule(lr){5-5}\cmidrule(lr){6-6}\cmidrule(l){7-10}
Deployment & $|\Delta D|$ & $|\Delta X|$ & $|\Delta t_{\rm td}|$ & Both / O / R / neither & T / B / R & All & $n$ & \multicolumn{2}{r}{Both resolvable} \\
\midrule
SONIC & 0/20 & 20/40 & 20/40 & 258/9/8/61 & 144/188/177 & $-3.27\ [-6.29, -0.53]$ & 335 & \multicolumn{2}{r}{$-2.99\ [-6.03, 0.00]$} \\
SuperMimic (repro.) & 0/20 & 20/40 & 20/40 & 324/0/4/8 & 110/219/214 & $-1.49\ [-4.53, 1.49]$ & 336 & \multicolumn{2}{r}{$-1.49\ [-4.53, 1.49]$} \\
Metatron & 0/20 & 20/20 & 0/20 & 137/9/43/147 & 47/65/94 & $+8.63\ [4.66, 12.69]$ & 222 & \multicolumn{2}{r}{$-2.25\ [-5.24, 0.47]$} \\
HEFT & 0/20 & 0/20 & 20/20 & 266/3/28/39 & 32/138/163 & $+7.44\ [2.45, 12.43]$ & 270 & \multicolumn{2}{r}{$-1.85\ [-7.04, 2.86]$} \\
ScaleBFM-XL & 0/20 & 0/20 & 0/20 & 248/4/28/56 & 70/140/163 & $+6.85\ [3.81, 10.12]$ & 292 & \multicolumn{2}{r}{$+0.34\ [-1.42, 2.06]$} \\
\bottomrule
\end{tabular*}
\par\smallskip
\begin{minipage}{\textwidth}\scriptsize
Timing uses paired geometric flights. O and R in the measurability column denote original only and retimed only. T and B score the original execution against $T_c$ and $B$. R scores the retimed execution against $B$. A resolvable request has a definite success or failure, even if the robot never takes off. The last estimate uses the $n$ requests resolvable in both runs.
\end{minipage}
\end{table*}

\subsection{Does the reversal depend on the target?}

On clean requests, SONIC leads by 10.50\,pp [8.24, 12.63] against $T_c$ and trails by 10.42\,pp [8.10, 12.50] against $B$. With the 120\,Hz speed estimate on the same high set, SONIC completes 43.8\% and SuperMimic 50.3\%, again reversing the reference order. Even scaling all measurable durations by a single factor, the median $B/T_c=0.777$ over valid targets, gives 42.4\% for SONIC and 50.7\% for SuperMimic; shortening alone can thus reverse this ranking.

The launch-matched target tests tracking fidelity given the requested speed. For gap clearance, one could instead preserve $T_c$ and correct the launch, or target the duration implied by the required apex. Benchmarks should therefore check consistency and specify which outcome matters.

Pooled over deployments, no reference completion (0/8,944) and 68/16,832 ballistic completions (0.40\%) have zero overlap with the scored target; against the original interval, the ballistic count is four. Requiring positive overlap before assignment preserves the reversal (Fig.~\ref{fig:census}c).

\subsection{Which landings are still early?}

For the two leaders, the matched sample covers 38.3\% of common high requests, with median geometric leads of 40\,ms for SONIC and 80\,ms for SuperMimic. In terms of~\eqref{eq:lead-identity}, both face a mean excess of 79.1\,ms; mean takeoff delays offset 52.4 and 28.0\,ms, respectively, while airtime shortfalls add 18.3 and 31.4\,ms.

Among early landings ($L>0$), 1,792/2,393 (74.9\%) for SONIC and 1,487/2,946 (50.5\%) for SuperMimic become on time or late against $B$; force measurements give 76.0\% and 45.7\%.

\subsection{Integration step}

For the two leaders, refining the integration step to 2.5\,ms on common high requests or to 1\,ms on the stratified sample shifted completion by $-1.1$ to $+3.5$\,pp without reversing either order. Each comparison used matched rollout schedules and 5\,ms scoring.

\section{Do Trackers Land on Time After Retiming?}\label{sec:retime}

\begin{figure*}[t]
\centering
\includegraphics[width=450bp]{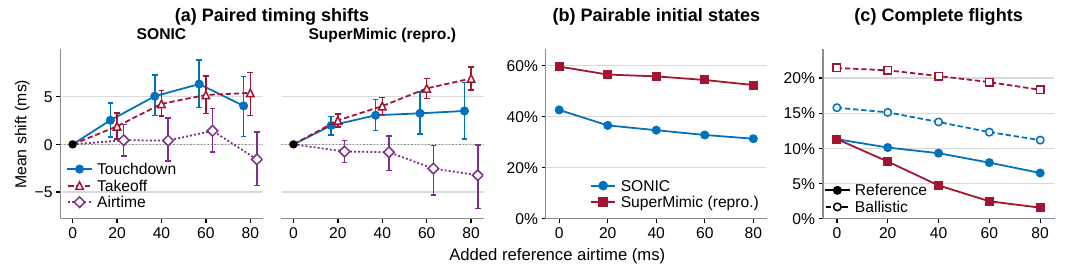}
\caption{Extending 240 reference flights. (a) Mean of within-motion median shifts with 95\% group intervals. Markers are offset by 3\,ms for clarity. (b) Starts with two measurable flights. (c) Completion over all 7,680 starts per condition. Bounding missing touchdown shifts between zero and the extension gives all-motion slope ranges of $[-0.04,0.84]$ for SONIC and $[-0.02,0.54]$ for SuperMimic (repro.).}
\label{fig:timing}
\end{figure*}

\begin{figure*}[t]
\vspace*{5bp}
\centering
\includegraphics[width=415bp]{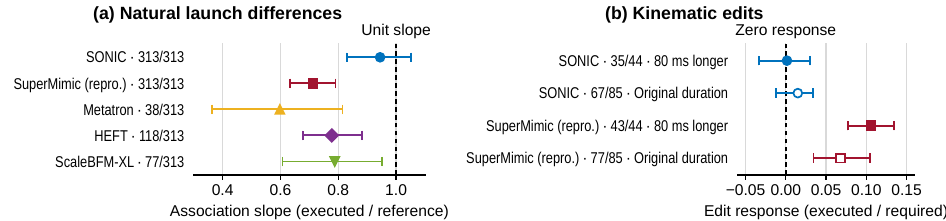}
\caption{Takeoff speed variation. (a) Slopes through the origin for executed versus reference speed differences across pose-matched jumps. Counts give measurable pairs out of 313. In (a) ScaleBFM-XL uses the reference pelvis as its local origin. (b) Within-motion response to a kinematic edit relative to a timing control. Counts give measurable motions out of all edited motions. Whiskers show 95\% bootstrap intervals over disjoint pairs in (a) and recording groups in (b).}
\label{fig:launch}
\par\vspace{-5bp}
\end{figure*}

\subsection{Holding the target fixed}

Does the robot fly differently when it sees a shorter reference? We score the original execution against $T_c$ (T) and against $B$ (B), then run the retimed reference from the same initial state and score it against the same continuous $B$ (R), using the original stops. Other requests compete with endpoints mapped to the nearest 5\,ms. R$-$B thus isolates the change in execution and observability, whereas R$-$T also changes the target.

SuperMimic reruns differ slightly (110 T completions versus 106 in the census). We pair its two runs within one session, matching environment indices and batch order, whereas the four released trackers reuse archived original runs.

\subsection{Constructing the retimed reference}

We edit one flight per comparison. For time $t$ since takeoff and $u=t/B$ in $[0,1]$, we sample the original pose at
\begin{equation}
 s(t)=t+(T_c-B)(3u^2-2u^3).
\end{equation}
This map has unit slope at both ends. We interpolate translations and joints linearly and root rotations along the shorter arc. During flight, we adjust root height so that CoM height follows $z(0)+v_0t-gt^2/2$. We preserve the motion through takeoff and advance the original landing pose and subsequent motion by $E$.

Of 1,000 stratified requests, 900 had a measurable $T_c$ and 829 a valid $B$. We required a unique bounded 5\,mm match to a nominal flight of at least five frames and a fitted acceleration within 5\% of $g$. After remeasuring $E$ and $v_0$ on the edited poses at 50\,Hz, we also required $|E|\leq10$\,ms and a change in $v_0$ of at most 0.05\,m/s. Of the 566 requests that passed, 230 had a sole below ground at the preserved landing pose. Checking penetration and joint limits every 1\,ms through flight and at the exact landing left 336 requests from 324 motions and 242 recording groups.

Selection removes the longest flights ($T_c$ at most 600\,ms; median 340\,ms in both sets), and median $E$ fell from 71 to 64\,ms. Moreover, retiming changes joint timing and height together and does not ensure whole-body feasibility.

\subsection{How much did the flights change?}

Among measurable pairs, median absolute changes in takeoff delay were zero, and those in airtime and touchdown time were at most 20\,ms (Table~\ref{tab:retime}); complete poses resolve 20\,ms. Because the 5\,ms records of four trackers omit sole heights when load exceeds 5\,N, we also apply the 5\,ms joint rule to all five deployments; median absolute touchdown shifts then range from 7.5 to 15\,ms. The package gives the joint and force results.

Over all 336 requests, R$-$B spans $-3.27$ to $+8.63$\,pp. The gains for Metatron, HEFT and ScaleBFM-XL chiefly reflect fewer truncations: of their newly completed requests, 37/40, 30/49 and 22/26 had been unresolved after truncation. Restricting both runs to resolvable outcomes gives $-2.99$ to $+0.34$\,pp, although this restriction selects different requests for each tracker.

Against each run's own command, completion rises by 9.8--39.0\,pp, but much of this gain already appears on rescoring. The lead separates the two effects,
\begin{equation}
 L_{\rm R}-L_{\rm T}=-E+(L_{\rm R}-L_{\rm B}).
\end{equation}
SuperMimic lands a median of 15.2\,ms early against $B$ with the original reference and 29.6\,ms early with the retimed one, so the residual partly reflects its response to the edit. SONIC, in contrast, lands 19.4\,ms late after retiming.

\begin{figure*}[t]
\vspace*{5bp}
\centering
\includegraphics[width=289bp]{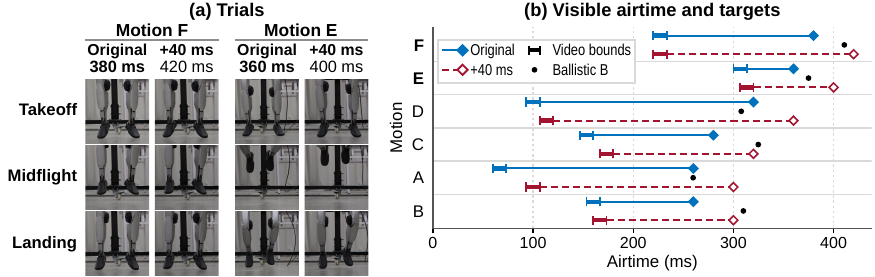}
\caption{SONIC on a physical G1. (a) Last contact, midflight and first renewed contact in the first trial per condition for the two longest nominal jumps. (b) Capped segments bound median visible airtime over three trials. Diamonds mark nominal targets and black dots give the ballistic duration $B$ shared by each pair.}
\label{fig:optical}
\par\vspace{-5bp}
\end{figure*}

\section{Longer Flights and Faster Launches}\label{sec:timing}

\emph{Extending the flight.}
We lengthened flights with a cubic Hermite map that preserves endpoint poses and takeoff velocity (Fig.~\ref{fig:timing}). Each motion had 32 starts, each a reset with terrain origin and initial history matched across doses. We took the first bounded joint-rule flight starting within $\pm100$\,ms of the requested takeoff, without a touchdown tolerance. For motions with at least two measurable doses, we regressed median touchdown time on extension with an intercept. Slopes averaged 0.113 for SONIC (181 motions) and 0.048 for SuperMimic (147 motions). At $+80$\,ms, only 31.3\% and 52.3\% of starts, respectively, yielded measurable pairs.

\par
\emph{Natural variation.}
Across disjoint takes, we greedily matched poses over the 120\,ms before takeoff, requiring measurable launches for both leaders and a speed gap of at least 0.30\,m/s. Slopes were 0.94 for SONIC and 0.71 for SuperMimic (Fig.~\ref{fig:launch}a). Faster jumps also tended to last longer and travel faster horizontally.

\emph{Exploratory launch edits.}
We imposed a ballistic CoM arc at fixed duration and blended velocities over 120\,ms on either side. Relative to timing-only controls, the median requested increments were 0.61\,m/s at low excess ($+80$\,ms) and 0.34\,m/s at high excess (original duration). The ratio of median executed to requested gains across paired motion medians was 10.6\% and 6.8\% for SuperMimic, and 0.15\% and 1.5\% for SONIC (Fig.~\ref{fig:launch}b).

To assess feasibility, we solved static inverse dynamics, minimizing peak torque relative to geared actuator limits under friction-limited contact. Limits were exceeded in 28/44 and 40/85 edits versus 20/44 and 30/85 controls, and every motion had frames without a contact solution, leaving no verified feasible subset. Edits concentrated in root velocity, which neither policy observes directly, elicited little response despite changes in joint velocity and height.

\section{Visible Airtime on a Physical G1}\label{sec:hardware}

We tested SONIC on six jumps with visible endpoints, most of them outside the high group. Each jump had three trials at its original duration and three with a 40\,ms raised-cosine extension, which starts after the takeoff measurement and preserves endpoint heights, so both conditions share $B$.

Two readers, including the operator, independently bracketed the events in masked 150\,Hz video. After masked adjudication of 13 disputed boundaries, we obtained the lower bound by subtracting the latest possible takeoff from the earliest touchdown and the upper bound from the opposite endpoints.

Visible airtime fell short of the nominal target in all 36 trials (Fig.~\ref{fig:optical}). For example, the 380 and 420\,ms nominal targets for motion F gave the same median interval of 220.0--233.3\,ms. In five motions, the upper bound on the median increase was below the extension, whereas for A the interval of 20.0--46.7\,ms includes the full extension.

Across the twelve conditions, the upper bounds on median visible airtime reached only 28--85\% of $B$. In closed-loop simulations of the same motions, median $X/B$ over three trials ranged from 44\% to 100\% under the joint rule. Only the simulation criterion requires unloading, and the gap warrants further study.

\section{Conclusion and Limitations}\label{sec:conclusion}

A robot can match the requested takeoff speed and still land early. In BONES-SEED G1, the median fitted downward acceleration is $0.83\,g$, and many references ask for more airtime than their takeoff speed permits.

On 7,784 high-excess flights, SONIC leads SuperMimic at eight of nine tolerance settings against reference timing. Rescoring the same executions against ballistic timing puts SuperMimic ahead at all nine. The sample overlaps the training data and includes only motions SONIC finished.

Retiming 336 references raises completion mainly by changing the scoring target. At a fixed ballistic target, completion differs by at most three percentage points where both runs can be judged. Retiming covers screened references with clean landing poses and does not ensure whole-body feasibility. On a physical G1, SONIC's median visible airtime falls short of the ballistic target on all six jumps.

These results provide a reference for training and benchmarking dynamic motion tracking: check references against ballistic timing before comparing trackers, and report flight events alongside motion-level success. If clearing a gap needs the full requested airtime, this check shows when the reference itself needs a faster launch. Neither leading controller raised its launch much when a reference requested a longer flight, which suggests that tracking poses alone does not teach the launch a flight needs. Checking training references against ballistic timing and making takeoff and touchdown explicit in training are natural next steps that we have not tested.

\section*{Acknowledgment}
OpenAI Codex was used to assist with writing analysis code and with language editing of the manuscript. The authors reviewed and verified all content and take full responsibility for it.

\IEEEtriggeratref{28}

\end{document}